\documentclass[runningheads,a4paper]{llncs}
\usepackage[utf8]{inputenc}
\usepackage[T1]{fontenc}
\usepackage[english]{babel}
\usepackage{graphicx}
\usepackage{booktabs}
\usepackage{enumitem}
\usepackage{array}
\usepackage{url}
\usepackage{tikz}
\usetikzlibrary{arrows.meta,positioning,fit,shapes.geometric,calc}
\usepackage{hyperref}
\hypersetup{hidelinks}
\newcommand{\imageorplaceholder}[3]{%
  \IfFileExists{#1}{\includegraphics[width=\linewidth,height=#2,keepaspectratio]{#1}}{%
    \fbox{\parbox[c][#2][c]{0.94\linewidth}{\centering\small #3\\[2pt]\texttt{[TODO\_TEAM: #1]}}}}}

\makeatletter
\def\ps@robospecs{%
  \def\@oddhead{\footnotesize UruBots -- UTEC, Uruguay\hfil$|$\hfil UruBots RoboCup@Home 2027}%
  \let\@evenhead\@oddhead
  \def\@oddfoot{}%
  \let\@evenfoot\@oddfoot}
\makeatother
\newcommand{\robospecs}{\newpage\pagenumbering{gobble}\pagestyle{robospecs}\thispagestyle{robospecs}}

\title{UruBots RoboCup@Home 2027\texorpdfstring{\\}{ }Team Description Paper}
\titlerunning{UruBots RoboCup@Home 2027}
\author{Pablo Moraes \and M\'onica Rodr\'iguez \and Sebasti\'an Barcelona \and Hiago Jacobs \and
Gabriela Flores \and Santiago Fern\'andez \and Augusto Calfani \and Igor Nunes \and
Gabriel da Silva \and William Moraes \and Ahilen Mazondo \and Yeffrey Farias \and
B\'arbara Flores \and Mart\'in Mattos \and Julieta Saras\'ua \and Shency L\'opez \and
Katerin Gonz\'alez \and Santiago Pereira \and Andr\'e Kelbouscas \and Bruna de Vargas Guterres \and Ricardo Bedin Grando}
\authorrunning{P. Moraes et al.}
\institute{Technological University of Uruguay\\
\email{pablo.moraes@utec.edu.uy}, \email{urubots.itrn@utec.edu.uy}\\
\url{https://urubots.uy/en-us/athome}}

\begin{document}
\maketitle

\begin{abstract}
This paper describes ROBBIE, the domestic service robot developed by team UruBots at the Technological University of Uruguay (UTEC) for the RoboCup@Home 2027 Open Platform League. ROBBIE is a mobile manipulator with a differential-drive base, a vertical torso lift, an AgileX Piper arm and a pan--tilt RGB-D head, running ROS~2 Jazzy on two onboard computers. This year the team focused on the Receptionist and Restaurant tasks, which ROBBIE performs end to end on the physical robot. The main developments are a distributed architecture in which every actuator moves only with fresh hardware feedback; guest descriptions and scene descriptions verified by a small local vision--language model; seat selection based on what the robot actually observes; request-driven speech recognition; a semantic map editor; and a natural language commander in which a local language model can only propose plans that a deterministic validator accepts. All processing runs onboard and the software is open source.
\end{abstract}

\section{Introduction}
UruBots is the robotics team of Technological University of Uruguay (UTEC), based at the ITR Norte campus in Rivera, Uruguay. At RoboCup 2025 the team took part in the @Work League~\cite{sodre2025work} and in the Rescue Robot League~\cite{farias2025rescue}, where it won first place in the Mobility sub-category, and has taken part in the FIRA RoboWorld Cup since 2023~\cite{moraes2024fira,moraes2025fira}. Its research covers robot design with Dynamixel actuators~\cite{moraes2023dynamixel}, learning-based autonomous driving~\cite{moraes2024bc,moraes2025cnn3d} and human--robot interaction with expressive and social robots~\cite{moraes2026hybridattention,peters2025remote}.

This paper accompanies the team's first application to the RoboCup@Home league~\cite{cfp2027}. Our robot, ROBBIE (Robbie@Home), was designed as a modular indoor service robot and as a research platform for the team's work on interaction and mobile manipulation. During this year we concentrated on two tasks: Receptionist, from the HRI Challenge, and Restaurant, as defined in RuleBook~2026.2~\cite{rulebook2026}. Both are executed end to end on the physical robot, as shown in the accompanying qualification video.

A guiding principle of our design is that uncertain perception or free-form language must not be mistaken for a correct action: a wrong statement about a guest or an invented command costs points and trust. For this reason, learned models in ROBBIE propose information that deterministic components check before the robot speaks or moves.

\section{Hardware Description}\label{sec:hw}
ROBBIE (see Annex) uses a differential-drive base built from two hoverboard brushless hub motors, controlled by an STM32 board running field-oriented control with Hall-sensor odometry, and a rear caster. A lead-screw torso lift, driven by a NEMA~23 stepper motor and an ESP32-S3 controller, moves the upper body vertically to adapt the working height to tables, people and the floor. An AgileX Piper arm with six degrees of freedom, a parallel gripper, about 626~mm of reach and 1.5~kg of payload is mounted on the side of the torso; an Orbbec DaBai DC1 RGB-D camera at the gripper base provides close-range views. The head carries an Intel RealSense D435 RGB-D camera on a pan--tilt unit actuated by two Dynamixel XL430 servos, which lets the robot look at people, scan rooms and follow the direction of its motion. A Hokuyo UST-05LX 2D LiDAR (270$^\circ$, 5~m range) is used for localization and obstacle avoidance. A directional RODE VideoMic GO II microphone captures speech, and a speaker provides the robot's voice.

\section{ROBBIE Functionalities}\label{sec:func}
All software runs on ROS~2 Jazzy and Ubuntu 24.04 and is organized as modular packages that can be launched per task. No external computer or cloud service is used.

\subsection{Distributed Architecture}
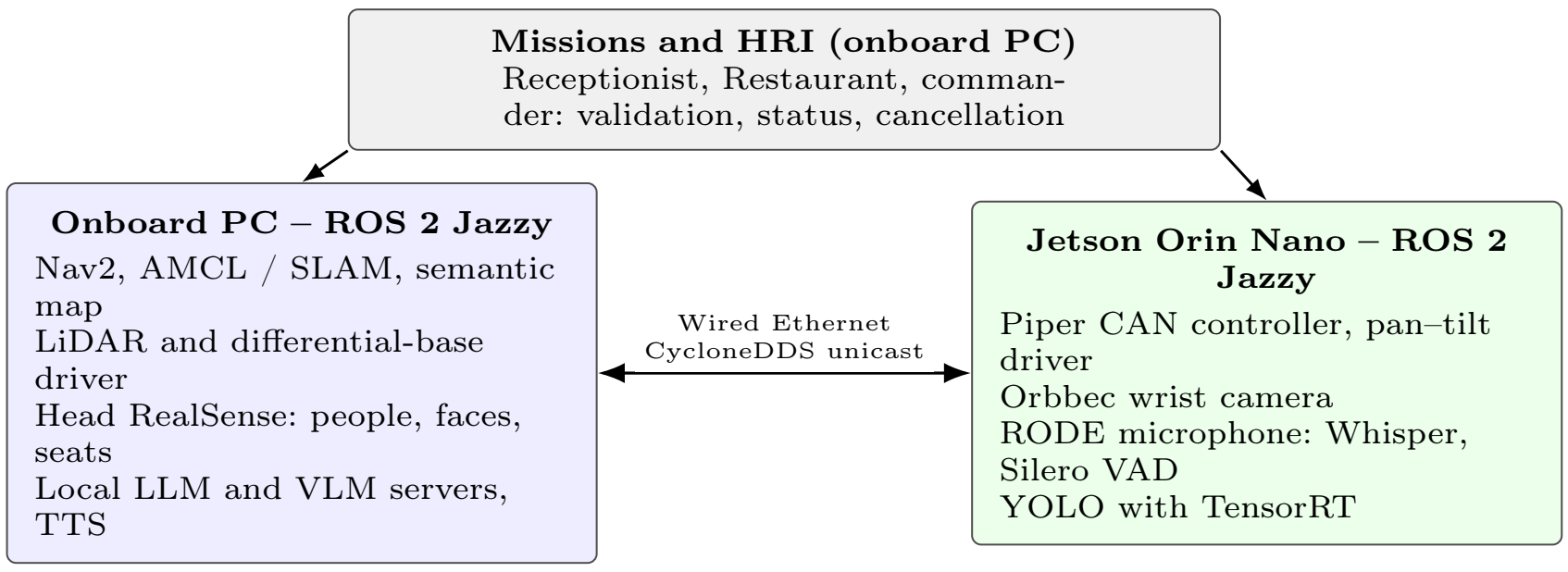
\begin{figure}[t]
\centering
\IfFileExists{figures/architecture.tex}{\resizebox{0.92\linewidth}{!}{\begin{tikzpicture}[font=\scriptsize,>=Latex,
  host/.style={draw=black!70,rounded corners=2pt,align=left,text width=4.1cm,minimum height=2.3cm,inner sep=6pt},
  task/.style={draw=black!70,rounded corners=2pt,align=center,text width=6.4cm,minimum height=.65cm,fill=gray!12,inner sep=4pt},
  arr/.style={-{Latex[length=1.7mm]},line width=.6pt}]
\node[task] (task) at (0,2.1) {\textbf{Missions and HRI (onboard PC)}\\Receptionist, Restaurant, commander: validation, status, cancellation};
\node[host,fill=blue!7] (nuc) at (-3.7,-.15) {\centering\textbf{Onboard PC -- ROS~2 Jazzy}\\[2pt]
\raggedright Nav2, AMCL / SLAM, semantic map\\LiDAR and differential-base driver\\Head RealSense: people, faces, seats\\Local LLM and VLM servers, TTS};
\node[host,fill=green!8] (jet) at (3.7,-.15) {\centering\textbf{Jetson Orin Nano -- ROS~2 Jazzy}\\[2pt]
\raggedright Piper CAN controller, pan--tilt driver\\Orbbec wrist camera\\RODE microphone: Whisper, Silero VAD\\YOLO with TensorRT};
\draw[arr] (task.south west) -- (nuc.north);
\draw[arr] (task.south east) -- (jet.north);
\draw[<->,line width=.65pt] (nuc.east) -- node[above,fill=white,inner sep=2pt,align=center,font=\tiny]{Wired Ethernet\\CycloneDDS unicast} (jet.west);
\end{tikzpicture}}}{%
\fbox{\parbox[c][3cm][c]{0.94\linewidth}{\centering\small Distributed ROS~2 architecture\\\texttt{[TODO\_TEAM: figures/architecture.tex]}}}}
\caption{Distributed ROS~2 architecture of ROBBIE. Drivers run on the computer attached to their hardware, and the two computers communicate over wired Ethernet with CycloneDDS in unicast mode.}
\label{fig:architecture}
\end{figure}

Each driver runs on the computer attached to its hardware (Fig.~\ref{fig:architecture}). The PC runs the base driver, LiDAR, head camera, Nav2, the task state machines, text-to-speech and the local language and vision--language model servers. The Jetson runs the Piper CAN controller, the pan--tilt driver, the wrist camera, YOLO inference with TensorRT and speech recognition. CycloneDDS is configured for unicast between the two fixed addresses with multicast disabled, so discovery does not depend on any wireless network, and no computer on the robot emits Wi-Fi. Raw images stay on the computer that captures them; only detections, states and compressed images cross the link.

\subsection{Low Level and Actuator Safety}
All actuator drivers start disabled. The base driver stops the wheels when velocity commands stop arriving. The Piper controller rejects enable requests without fresh CAN feedback, checks joint limits and publishes measured joint states separately from commanded targets. The pan--tilt driver, based on the team's experience with Dynamixel actuators~\cite{moraes2023dynamixel}, starts without torque. On the real head, the tilt axis rests about 6$^\circ$ below the commanded angle under gravity; the interaction node measures this error with the servo feedback while the head is still and learns a command offset, bounded to 12$^\circ$, so that gaze and scanning angles stay accurate. The pan--tilt driver also monitors the Dynamixel hardware-error register: after an overload it reboots only the affected servo, restores its configuration and its last goal in the same multi-turn reference, and stops trying after three reboots per minute.

\subsection{Localization and Navigation}
Navigation uses Nav2 with a 2D LiDAR. In known environments, such as the Receptionist arena, the robot localizes with AMCL on a saved map. In Restaurant, where the arena is unknown, the robot builds the map online with SLAM Toolbox while it searches for the barman and the customers. Task code sends goals through the \texttt{navigate\_to\_pose} action and treats only a successful result as arrival. Our previous work on navigation in ROS and Gazebo and on situation-aware locomotion of mobile manipulators in shared spaces~\cite{dasilva2024nav,wmoraes2026dualcobots} guided the configuration of the navigation stack for indoor environments with people.

\subsection{Semantic Map Editor}
A semantic layer stores named waypoints with position and heading, room polygons and furniture zones, separately from the navigation configuration. We developed a browser-based editor to build and correct it on top of the occupancy map. A waypoint can be placed with the mouse, oriented by clicking where the robot should face, edited numerically, or copied from the robot's current localized pose, which is the most precise option in practice. When the map is saved, the running task reloads the waypoints before its next navigation goal, and the navigation server loads the same map file.

\subsection{People Detection and Face Recognition}
People are detected with YOLOv8-pose~\cite{ultralytics}, which provides body keypoints used to find the person to address, to detect a raised hand calling the robot and to classify people as standing or seated. Faces are detected and aligned with YuNet and encoded as 128-dimensional SFace embeddings from the OpenCV model zoo. A session memory associates each guest's name, favorite drink and face, and a quality filter rejects blurred or poorly framed crops during enrollment. Guest profiles live only for the current session, and synthetic profiles left by earlier software versions are removed at start-up.

\subsection{Guest Description with a Local VLM}
In Receptionist, the robot describes the first guest to the second one, and each wrong attribute is penalized. ROBBIE combines two sources. Rule-based perception estimates shirt, trouser and hair colors from regions aligned with the body keypoints and abstains when its confidence is low. In parallel, a small vision--language model, SmolVLM-500M~\cite{marafioti2025smolvlm} quantized to 8 bits (about 0.8~GB of memory), runs on the PC and answers short yes/no and color questions about a crop of the detected person. The VLM can only confirm or remove information: a shirt color is kept only when both sources agree, and glasses or a hat are mentioned only after a clear positive answer. The VLM is queried only when a person has been detected, since on frames without people it produced plausible but false answers. Its three questions take about 30~s on the CPU and run in the background while the guest is talking, so they do not delay the interaction.

\subsection{Scene Understanding and Seat Selection}
When ROBBIE arrives in the living room, the head first looks straight ahead and low, toward the sofa, and then sweeps the room in two rows of five views. Chairs, couches and benches are detected with a COCO-trained YOLO model, people and their posture with YOLOv8-pose, and all detections are converted to bearings relative to the robot and merged across views. A seat is considered occupied when a seated person overlaps it. The first, frontal view is also sent to the VLM, which returns a one-sentence description of what is happening in the room in about 11~s; the robot says it before introducing the guests. The robot then offers a seat only if it observed it free, describes its location relative to the guest (e.g., ``please take a seat on the couch, on your right'') and turns its head toward it. If no free seat was observed, the robot asks the host for help instead of guessing.

\subsection{Audio}
Speech recognition runs on the Jetson with Whisper~\cite{radford2023whisper} (\texttt{base.en}, int8) and Silero voice activity detection, fully offline. Listening is request-driven: each question opens an identified listening window marked by a short beep, the microphone is muted while the robot speaks, and the result is returned only to the task that asked. Task-specific parsers extract names, drinks, menu items and yes/no answers from the transcription and tolerate the recognition errors that Whisper makes most often in our environment, which lets the robot avoid unnecessary confirmation questions. The recognition node, which owns the microphone, also forwards the audio stream to a doorbell detector.

\subsection{Speech Output and Gaze}
Speech is synthesized locally with Piper TTS. During conversations the head is centered on the speaker's face and, when introducing guests, the robot looks at the person being addressed. These behaviors build on the team's research on attention estimation with an expressive robotic head and on interaction with social robots~\cite{moraes2026hybridattention,peters2025remote}.

\subsection{Manipulation}
\noindent\begin{minipage}[t]{0.59\linewidth}
The arm is commanded with named joint-space poses calibrated on the real robot, such as a presentation pose in which the open gripper is offered to a person, a carrying pose and a rest pose. The gripper can be opened or closed without moving the arm. Fig.~\ref{fig:manipulation} shows the arm. Handovers are confirmed by voice before the gripper closes, and objects are released by opening the gripper. A MoveIt configuration of the full robot is available, and autonomous grasping with the wrist camera is being prepared, building on the team's experience with mobile manipulators in RoboCup@Work and with a UR5 arm on a Husky platform~\cite{sodre2025work,sodre2024husky}.
\end{minipage}\hfill
\begin{minipage}[t]{0.38\linewidth}
  \vspace{2pt}
  \centering
  \makeatletter
  \def\@captype{figure}
  \makeatother
  \includegraphics[width=\linewidth,height=3.4cm,keepaspectratio]{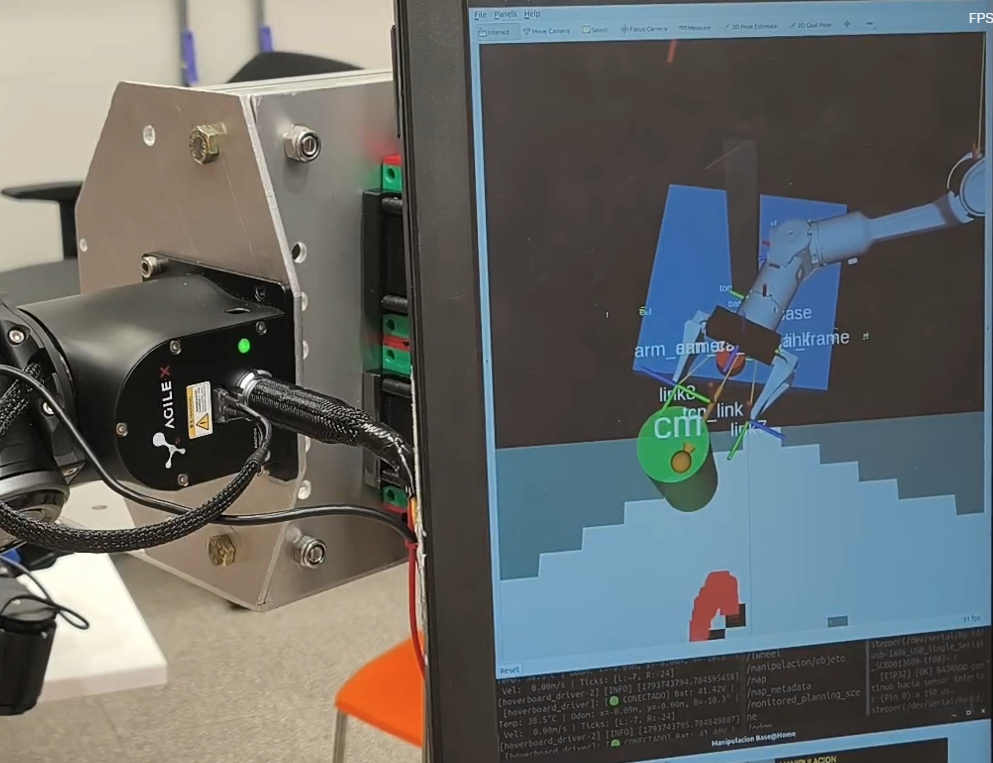}
  \caption{Piper arm on the torso and its motion visualization.}
  \label{fig:manipulation}
\end{minipage}

\subsection{Natural Language Commands}
For general-purpose commands, a commander compiles English and Spanish requests into structured plans with a deterministic parser and the semantic map. A plan lists named skills with arguments, retries, timeouts and failure handling. Before execution, a validator checks the number of steps, skill availability, arguments and referenced places, and rejects any plan that uses an unavailable skill. The robot summarizes the plan and asks for confirmation, and the executor records the state of each step and can cancel the active navigation goal. When the parser does not understand a sentence, a local language model, Qwen2.5-1.5B~\cite{qwen2025} quantized to 4 bits (1.9~GB of memory, 0.4~s median response on the PC), proposes actions under a grammar restricted to the robot's actions, places and objects. Its output goes through the same compiler, validator and confirmation, so free-form model output never reaches the actuators.

\section{Tasks}\label{sec:tasks}
\subsection{Receptionist}
ROBBIE waits at the entrance and greets each guest, asks for the guest's name and favorite drink, and memorizes the face. It guides the guest to the living room, describes the room, introduces the guests to each other and offers a free seat that it has observed. When the second guest arrives, the robot also describes the first guest using the verified attributes. Finally, it asks the second guest for their bag, offers the open gripper in the presentation pose, closes it after a spoken confirmation, carries the bag to the drop location and releases it by opening the gripper (Fig.~\ref{fig:tasks}a). A single command starts the whole task on the robot, including navigation, the language and vision--language model servers and the arm.

\subsection{Restaurant}
\begin{figure}[t]
  \centering
  \setlength{\fboxsep}{0pt}
  \newcommand{\robbietaskphoto}[1]{%
    \fbox{%
      \parbox[c][4.6cm][c]
        {\dimexpr\linewidth-2\fboxrule\relax}{%
          \centering
          \includegraphics[width=\linewidth,height=4.6cm,keepaspectratio]{#1}\par
        }%
    }%
  }

  \def\taskw{0.49}
  \begin{minipage}[t]{\taskw\linewidth}
    \centering
    \robbietaskphoto{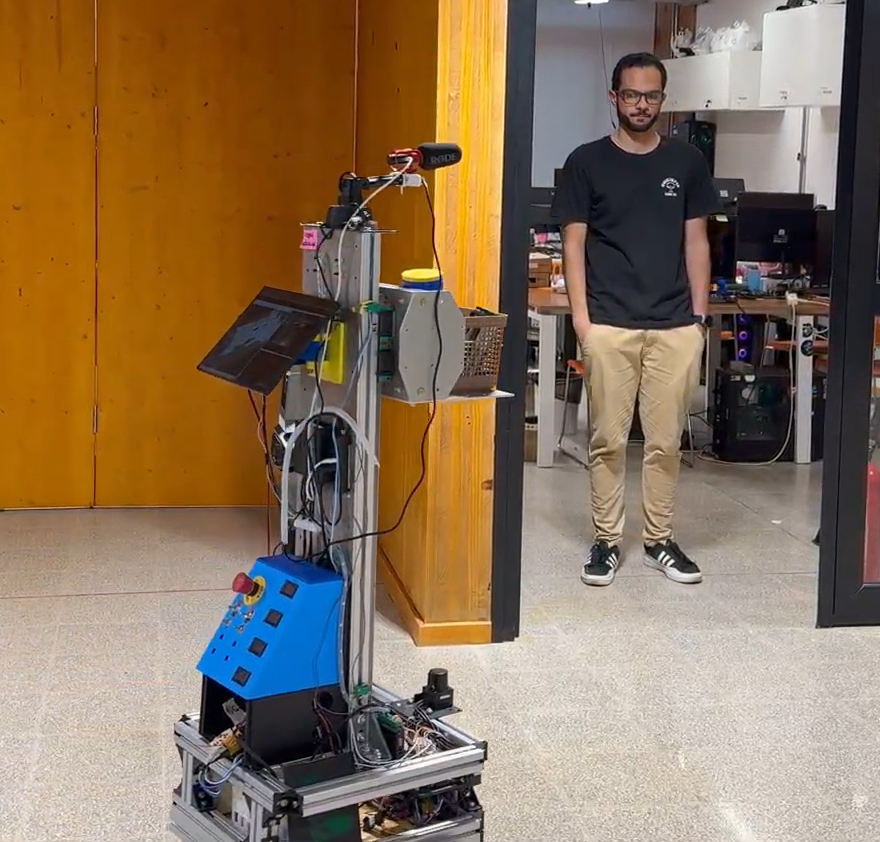}\par
    \small (a) Receptionist
  \end{minipage}\hfill
  \begin{minipage}[t]{\taskw\linewidth}
    \centering
    \robbietaskphoto{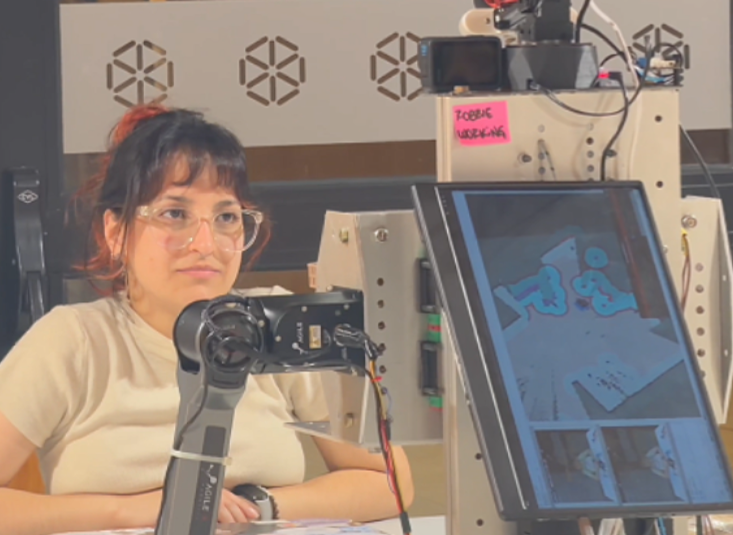}\par
    \small (b) Restaurant
  \end{minipage}

  \caption{ROBBIE performing the Receptionist and Restaurant tasks.}
  \label{fig:tasks}
\end{figure}

The robot starts next to the bar in an unknown environment and identifies the barman as the first person raising a hand, confirming the choice twice. It then turns in place to find customers calling with a raised hand, building the map while it navigates to them. It takes each order by voice, confirms it with a yes/no question and returns to the bar. The barman places the item in the gripper, which the arm presents in a calibrated pose, and the robot delivers it to the customer with the gripper and a tray before looking for the next order (Fig.~\ref{fig:tasks}b).

\section{Lessons from Real-Robot Deployment}\label{sec:lessons}
The following observations, all made during real runs, shaped the design described above and may be useful to other teams.

\textbf{Ground the VLM on a detected person.} In an early test with nobody in view, SmolVLM still reported a shirt color, taken from a blue counter in the background. The VLM is therefore queried only on the crop of a detected person, and it can only confirm or veto what rule-based perception proposes.

\textbf{Ask one simple question per call.} A single multi-part question about the room (people, activity and free seats) returned an unusable one-token answer, while the instruction ``Describe this image in one sentence'' produced correct descriptions such as a person sitting on a blue couch, in about 11~s. Each VLM call now contains exactly one short question.

\textbf{Measure actuators instead of trusting their models.} The tilt measured by the servo differed by 6.2$^\circ$ from the commanded angle, enough for the start-up check to disable face tracking. A feedback-based offset learned at run time replaced a fixed calibration constant and works across head positions.

\textbf{Keep a single source of truth for poses.} The map editor stored waypoint headings in degrees while the task executor read quaternions, and the robot arrived at the door rotated by about 90$^\circ$. All components now read the same field, and the executor logs the heading of every goal it sends.

In every case the fix was to make the robot check its own assumptions against measurements at run time, which is the principle behind the verification steps of Sections~\ref{sec:func} and~\ref{sec:tasks}.

\section{Conclusions and Future Work}\label{sec:conc}
The robot performs Receptionist and Restaurant end to end, with all processing onboard, actuators gated on hardware feedback, and language and vision--language models used only where their output can be checked.

For the coming months the team is working on autonomous grasping of household objects with the calibrated wrist camera, door opening, person following and guiding for the HRI Challenge, a larger set of skills for general-purpose commands, and repeated logged trials to measure task success rates. The VLM verification module, the semantic map editor, the feedback-gated Piper and pan--tilt drivers, the request-driven voice interface and the constrained commander are independent ROS~2 packages that other teams can reuse (see the Annex). The source code of ROBBIE is available under the Apache-2.0 license at \url{https://github.com/UruBots/robbie-at-home}, and the team's publications are listed at \url{https://urubots.uy/en-us/research}.


\clearpage
\robospecs{}
{\footnotesize
\noindent\begin{minipage}[t]{0.52\textwidth}\vspace{0pt}
\textbf{Hardware Description} (see Fig.~\ref{fig:robbie})
\begin{itemize}[nosep,leftmargin=*]
\item Dimensions and weight: 620 $\times$ 540 $\times$ 1440~mm (W $\times$ D $\times$ H); 47~kg.
\item Base: differential drive, 2 hoverboard hub motors, STM32 FOC board.
\item Manipulator: AgileX Piper, 6 DoF, parallel gripper.
\item Torso: lead-screw lift, 1 DoF, NEMA~23 stepper, ESP32-S3*.
\item Head: pan--tilt, 2 DoF, 2$\times$ Dynamixel XL430* (overload recovery).
\item LiDAR: Hokuyo UST-05LX (2D, 270$^\circ$, 5~m).
\item RGB-D: Intel RealSense D435 (head); Orbbec DaBai DC1 (wrist).
\item Microphone: RODE VideoMic GO II (directional).
\item Power: 3 lithium battery packs, 10S3P configuration. The red emergency stop cuts power to the mobile base, the arm and the lift column.
\item Computing: x86 PC (CHUWI LarkBox S, Intel i3-1220P) and NVIDIA Jetson Orin Nano 8~GB; rear monitor for software.
\end{itemize}

\end{minipage}\hfill
\begin{minipage}[t]{0.45\textwidth}\vspace{0pt}\centering
\includegraphics[height=6.4cm,keepaspectratio]{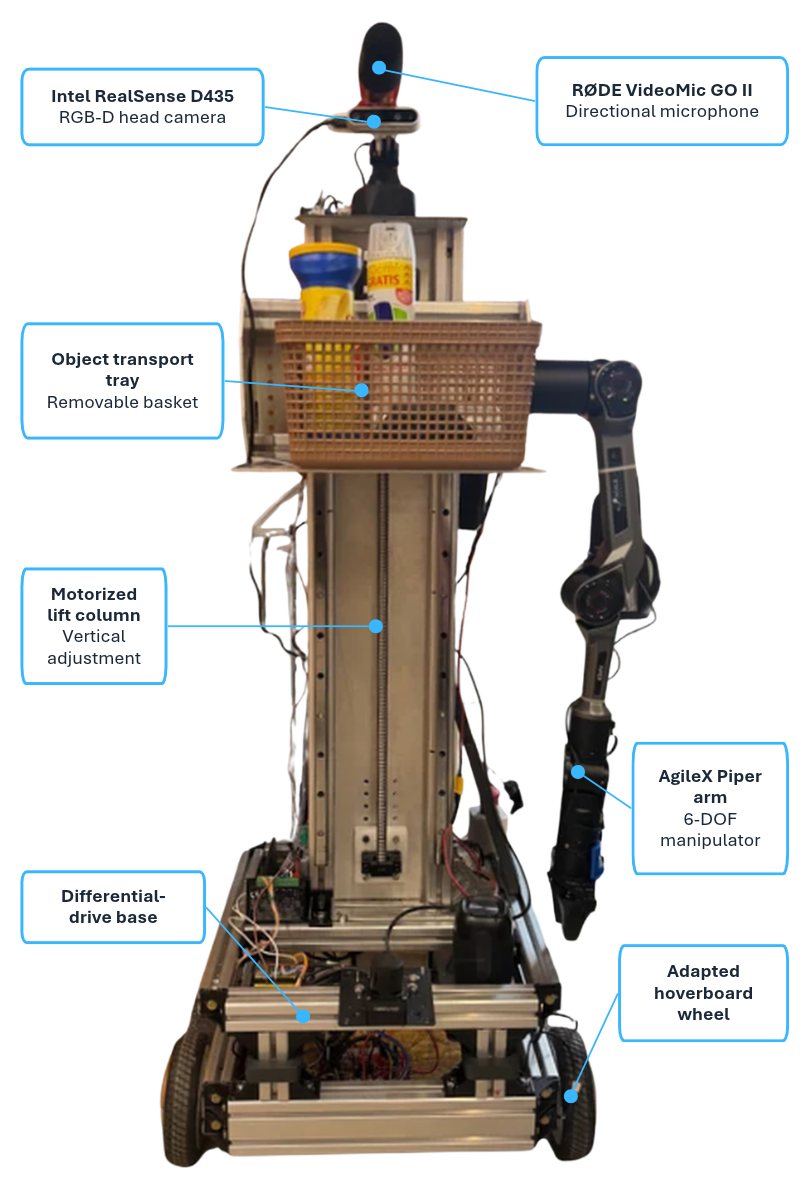}\\[3pt]
\includegraphics[height=6.4cm,keepaspectratio]{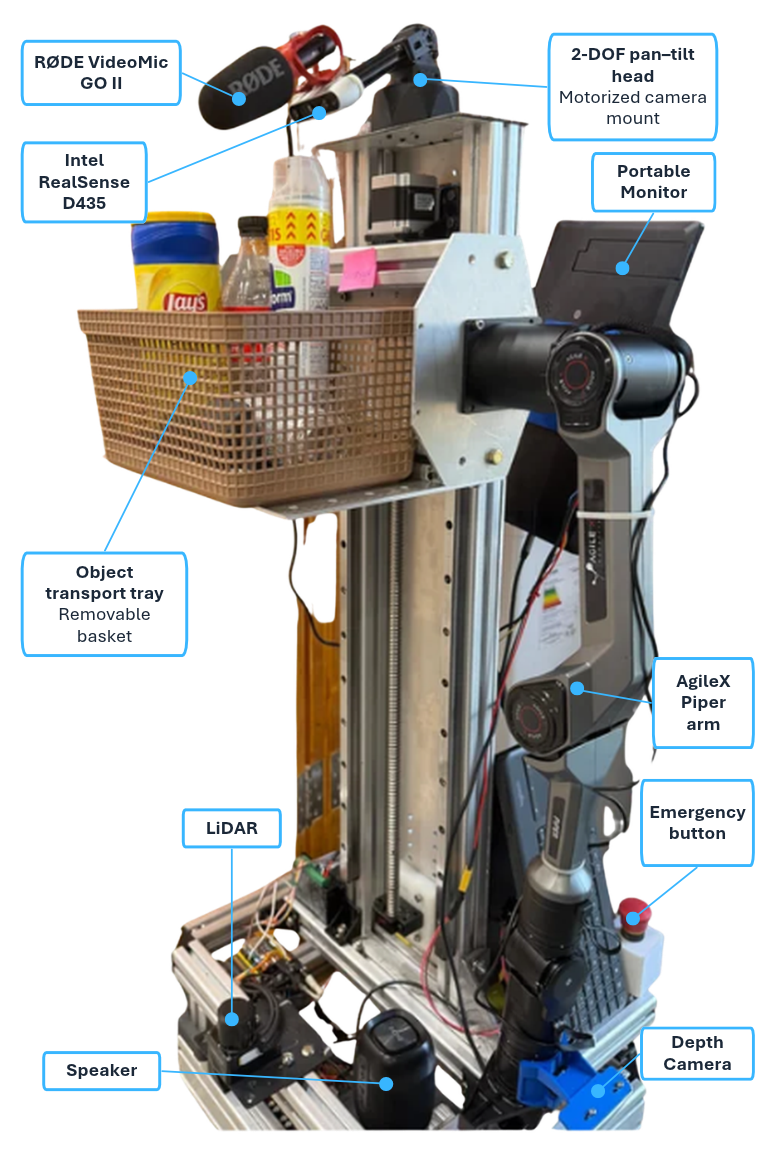}\\[3pt]
\makeatletter\def\@captype{figure}\makeatother
\caption{Front and side view of ROBBIE with its main components.}
\label{fig:robbie}
\end{minipage}

\medskip
\textbf{Software Description}
\begin{itemize}[nosep,leftmargin=*]
\item OS and middleware: Ubuntu 24.04, ROS~2 Jazzy, CycloneDDS (unicast).
\item Base firmware: hoverboard-firmware-hack-FOC (GPL-3.0) with our configuration and patches*.
\item Drivers: realsense2\_camera (D435); V4L2 with OpenCV (DaBai DC1); urg\_node (Hokuyo UST-05LX); Dynamixel SDK; Piper SDK.
\item Navigation and mapping: Nav2, AMCL, SLAM Toolbox; semantic map editor*.
\item Objects and people: Ultralytics YOLOv8 with TensorRT on the Jetson; YOLOv8-pose; OpenCV.
\item Faces: OpenCV YuNet and SFace; session face memory*.
\item Speech: Whisper (faster-whisper, \texttt{base.en}), Silero VAD, sounddevice; request-driven listening*.
\item Speech output: Piper TTS (en\_US-lessac-medium).
\item Language and VLM: command compiler and plan validator*; Qwen2.5-1.5B and SmolVLM-500M with llama.cpp; VLM-verified guest attributes*.
\item Manipulation: Piper controller with feedback-gated enable*; MoveIt~2 for arm planning.
\item Pan--tilt: Dynamixel driver with torque gating and overload recovery*.
\item Tasks: Receptionist and Restaurant*.
\end{itemize}
\textbf{External Devices.} None: all computing runs on the two onboard computers.\\
\textbf{Cloud Services.} None: speech, language and vision--language models run offline onboard.
\medskip
\noindent\textbf{Reusable Software Components} (Apache-2.0, \url{https://github.com/UruBots/robbie-at-home}; components marked in Fig.~\ref{fig:robbie} and the list above with *).\par\smallskip
\noindent\begin{tabular}{@{}>{\raggedright\arraybackslash}p{0.27\textwidth}>{\raggedright\arraybackslash}p{0.70\textwidth}@{}}
\toprule
Component & Function and reuse\\
\midrule
VLM verification* & Confirms or vetoes rule-based guest attributes and produces scene descriptions; plain Python, no ROS dependency.\\
Semantic map editor* & Browser editor for rooms, zones and waypoints with heading; waypoints can be copied from the localized pose.\\
Request-driven voice* & Whisper and VAD node with identified listening windows and an audio stream for other detectors.\\
Pan--tilt driver* & Dynamixel driver with torque gating, multi-turn goals and overload recovery.\\
Piper controller* & Feedback-gated enable, named joint-space poses, gripper-only commands.\\
Commander and executor* & Bilingual command compiler, plan validator, retries, cancellation and grammar-constrained LLM fallback.\\
\bottomrule
\end{tabular}

\textit{* developed by UruBots.}
\medskip
\noindent\textbf{Team:} UruBots, Technological University of Uruguay (UTEC), ITR Norte, Rivera, Uruguay.\\
\textbf{League:} RoboCup@Home 2027, Open Platform League (OPL).\\
\textbf{Contact:} \email{pablo.moraes@utec.edu.uy}, \email{urubots.itrn@utec.edu.uy}\\
\textbf{Web:} \url{https://urubots.uy/en-us/athome}. \textbf{Repository:} \url{https://github.com/UruBots/robbie-at-home} (Apache-2.0).\\
\textbf{Qualification video:} \url{https://youtu.be/eArHLhDvqFw}

}
\end{document}